\documentclass[a4paper,11pt]{article}
\usepackage[margin=2.5cm]{geometry}
\usepackage[T1]{fontenc}
\usepackage[numbers]{natbib}
\usepackage{amsmath,amssymb,amsfonts}
\usepackage{graphicx}
\usepackage[table,svgnames,dvipsnames]{xcolor}
\usepackage{booktabs,multirow,array,makecell}
\usepackage{comment}
\usepackage{multicol}
\usepackage[normalem]{ulem}
\definecolor{morange}{rgb}{0.8,0.2,0}
\definecolor{mblue}{rgb}{0,0.1,0.8}
\definecolor{mgreen}{rgb}{0,0.8,0.1}
\definecolor{mred}{rgb}{1,0,0}

\newcommand{\ale}[1]{{\leavevmode\color{black}{#1}}}

\usepackage{algorithm}      
\usepackage{algorithmic}    
\usepackage[colorlinks=true,allcolors=blue]{hyperref}

\title{Explainable Federated Model for Carbon Emission Monitoring and Policy Support}
\author{Aleakhya Pandeti, Pranav M. Pawar\thanks{Corresponding author: pranav.pawar@dubai.bits-pilani.ac.in}, Mithun Mukherjee, Raja Muthalagu\\[4pt]
\small Department of Computer Science, Birla Institute of Technology and Science, Pilani\\
\small Dubai Campus, Dubai, United Arab Emirates}
\date{\today}

\begin{document}
\maketitle

\begin{abstract}
Carbon emission is a common by-product of today’s intensive developments in multiple sectors that utilize natural resources. Undoubtedly, the unchecked emissions from direct and indirect sources significantly contribute to global warming and climate change. Therefore, regular monitoring and assessment of carbon output are crucial for achieving sustainable goals as well as informed policy-making. At the same time, due to the availability of advanced technology, it has become easier to obtain information about emissions and factors that affect them. However, most of these models take centralized data, therefore either raising privacy concerns or failing to provide actionable insights. This paper aims to propose a federated learning framework that enables decentralized training on emission data while ensuring data privacy. We consider an effective neural net model to build local client models, whose knowledge is aggregated for the global model under a federated framework for comparative analysis. Additionally, we incorporate 
SHapley Additive exPlanations (SHAP) for local and global level interpretability.  This enables to generation of a text summary using the Chatbot API for human-understandable policy recommendations. The outcome of this paper is a policy recommendation system that utilizes federated learning and XAI to identify high-impact emission features and suggest targeted strategies to mitigate them. The proposed framework aims to guide policy-makers and environmentalists with data-driven insights for climate actions based on carbon emissions on both local and global scales. It is important to note that the combination of federated learning, explainability, and automated policy recommendation generation makes the framework practical.
\end{abstract}


\section{Introduction}\label{sec:introduction}
\ale{Carbon} emissions refer to the release of carbon dioxide and other greenhouse gases into the atmosphere that originate from various sources, such as industrial activity, fossil fuel combustion, and deforestation. These emissions are a major contributor to climate change and cause long-term issues, including environmental degradation, health problems in humans, and economic instability, all of which could ultimately lead to natural disasters. Understanding carbon emissions, a major greenhouse gas, is a more cost-effective and sustainable approach to managing risks and identifying trends that will help to make informed decisions to meet global climate targets, promoting preservation and protection \cite{b1}.

It is therefore vital to analyze not only the ecological impact of carbon emissions but also the underlying contributors shaped by globalization and energy use. Recent studies highlight that globalization can influence emission levels by accelerating technology transfer, trade activity and enabling the adoption of renewable energy across countries \cite{b2}. In many cases, renewable energy consumption facilitated by global cooperation has been shown to significanty reduce per capita carbon emissions when addressed adequately \cite{b3}. High emission level are often linked to unsustainable practices, poorly regulated industrial zones, or vulnerable ecosystems undergoing degradation \cite{b4}. Identifying these drivers allows policymakers to take steps such as investing in cleaner energy sources and technologies, conserving forests, and improving regulations to minimize further damage and progress toward climate resilience.

Traditional climate control strategies focus on standard regulatory measures set at global or national levels. These strategies include emissions caps, reforestation efforts, the promotion of renewable energy, and energy efficiency standards for industries and households. Furthermore, most of these strategies are the result of conventions, conferences, and global summits where standards are only for participating countries, as seen in the Kyoto Protocol \cite{b5} or the Paris Agreement \cite{b6}. 
Traditional techniques also heavily depend on manual data collection and periodic evaluations, which require a higher degree of human intervention. Though these strategies are effective for global climate action, they are time-consuming and often lack real-time adaptability for comparative insights at the local and global levels to build dedicated strategies for regions. They are often unable to capture and understand the dynamic and complex nature of climate change effectively. 

Machine Learning leverages traditional methods to offer advanced capabilities for monitoring carbon emissions or climate change in general by analyzing complex datasets to uncover patterns, trends, and high-impact factors. Machine Learning models can integrate data from various sources, including satellite imagery, industrial activity logs, land use data, and atmospheric CO\textsubscript{2} measurements to accurately estimate emissions and understand the causes contributing to it \cite{b7}. 

Supervised learning approaches in ML are used to predict emission levels based on historical and environmental variables \cite{b8}, while, unsupervised methods help categorize emission sources and uncover hidden structures by identifying patterns and trends to find similarities and form groups of data samples, this helps with localized analysis and scalable monitoring based on required learning methods, which traditional methods often lack. Furthermore, when ML models are combined with Explainable AI techniques, they can offer interpretable insights into which features affect emissions, thus providing valuable guidance for policymakers and environmental agencies in designing targeted mitigation strategies.

\begin{figure}[!t]
  \centering
  \includegraphics[width=0.9\textwidth]{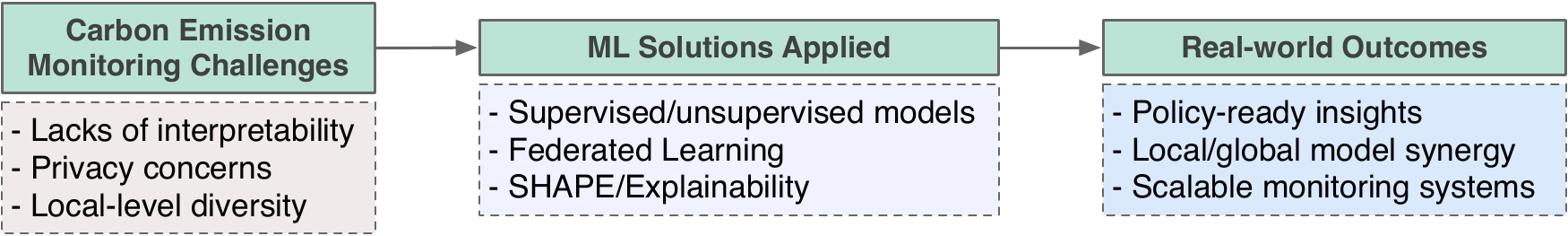}
  \caption{Machine learning solutions for carbon emission monitoring challenges}
  \label{fig_emissions}
\end{figure}

\subsection{Global and Local Emission Challenges}
To effectively address climate change, there is a need to understand both global carbon emission trends and country/local level factors that drive emissions in the region. Understanding the carbon footprint is necessary for assessing progress toward sustainable development, as it reflects not only the total emissions produced but also the efficiency and sustainability of economic systems \cite{b9}. However, a major disadvantage is the problem of shaping local policies based on the standards set for global emissions without addressing the unique needs, vulnerabilities, and socio-economic contexts of individual regions, an approach that may do more harm than good \cite{b10}. Global climate models typically offer broad assumptions, and they often overlook local factors. On the other hand, local emission data can provide specific insights but lack global context. Studies emphasize that accurate carbon footprint assessment must integrate global sustainability targets with local realities \cite{b11}. This makes it difficult to translate local emission reduction efforts into measurable global impact or to design global strategies that are practical and equitable at the local level.

Furthermore, different regions vary greatly in terms of their data availability on how it is collected, how often, and on what metrics, etc., and factors such as topography, population density, urban planning, and local climate patterns play an important role in how emissions are measured and identified \cite{b12}. These differences create complexities that cannot be captured through traditional modeling approaches.

Another critical challenge is the issue of data protection and privacy. Local stakeholders such as industries and governments are often reluctant to share raw emission data due to concerns about national security or information perceived as sensitive by the government. This deliberation hinders the development of robust, collaborative models capable of learning from diverse contexts.

To overcome these challenges, the study introduces a federated learning \cite{b13} based framework that enables collaborative modeling across multiple decentralized emissions data stored as clients without data sharing. This approach ensures both data privacy and scalability by allowing regions to contribute knowledge without exposing sensitive information. The global model gets an aggregated result of the knowledge served by each client without raw data, thus providing a fairer comparison of emission drivers across local and global contexts. 

The additional innovation of this paper lies in the integration of Explainable AI, specifically SHAP \cite{b14}, to interpret model outputs. While most prior work stops at emission analysis, our approach goes a step further by converting the results into understandable explanations using feature contributions. We further enhance this interpretability by integrating DeepSeek Chatbot into the system pipeline, which transforms the SHAP outputs into a text response for policy recommendation. This novel integration ensures that the technical insights are not only accurate but also actionable for stakeholders. 

The integration of federated learning with explainable AI techniques provides a direction toward creating unified and flexible systems that are highly useful for developing targeted, effective, and inclusive climate policies that can scale from local-level interventions to global strategies. 

\subsection{Study Design and Key Components }
This research proposes an integrated machine learning framework for monitoring and interpreting carbon emissions using CO\textsubscript{2} data at both the global and local levels while focusing on transparency, privacy, and deriving actionable insights. The key contributions of this work, given below, enable a scalable and explainable climate monitoring system:

\begin{itemize}
\item \textbf{Data Preprocessing and Handling}: The study begins with the usage of visualization tools to uncover relationships between various environmental factors contributing to emissions, while also handling any missing values, irrelevant columns, and label encoding categorical values to be used for model training. 

\item \textbf{Emission Classification through Machine Learning}: In this step, the methodology utilizes both unsupervised and supervised machine learning techniques to categorize records based on the extent of their emissions. Clustering methods are used to define emission categories without prior labels, creating emission severity groupings based on the inherent data structure. These clusters were then used as target labels in predictive model building using supervised learning techniques to identify the classes and understand contributing features.

\item \textbf{Federated Learning for Privacy-Preserving}:
Following the model building and evaluation, the study incorporates the implementation of a federated learning framework that enables model training across decentralized datasets. Rather than aggregating sensitive national emission data into a central server, the federated system allows each local client to train on its data and only transfer relevant weights based on its performance, thus sharing only model updates with a global server.

\item \textbf{Explainable AI for Interpretable Climate Insights}:
Many machine learning models act as black boxes, producing predictions without clarifying the reasoning behind them. To address this, our framework incorporates Explainable AI (XAI) techniques. Specifically, we use SHAP to interpret and visualize how individual features contribute to emission predictions. Furthermore, we integrate the DeepSeek chatbot into the system architecture to summarize the most influential SHAP values into clear, human-understandable policy recommendations. This component enhances the transparency of the predictive system and makes it accessible to stakeholders. 
\end{itemize}

This paper thus comprises a federated learning framework with SHAP-based explainability that enables decentralized training across countries while preserving data. By applying relevant preprocessing, cluster-based labeling, and a lightweight neural-net architecture, multiple client models contribute to the global model, capturing both global and local emission patterns. The model results are made transparent, interpretable, and insightful with the incorporation of XAI techniques, here SHAP-based results, that are visualized through a Streamlit Application along with a text response to summarize the visual results, thus providing policymakers with actionable guidance for mitigation strategies. The outcome of this research is a policy recommendation system that integrates federated learning with XAI to generate trustworthy, interpretable, and localized insights.

\subsection{Organization}

The remaining part of the paper is organized into four sections. Section 2 discusses the related work on applications of ML in carbon emission mitigation as well as federated learning applications in emission monitoring. Section 3 gives details about the proposed federated learning model for global and local levels, along with explainable AI insights of carbon emission monitoring. Section 4 provides results and discussion, along with the application of the model in real-world scenario. Finally, the paper concludes with future directions and references.

\section{Related Work}

This section overviews the machine learning/deep learning models for carbon emission monitoring and federated learning-based applications in climate change control.

\subsection{Machine Learning/Deep Learning Applications for Carbon Emission Monitoring}
In the following, we discuss the most related research work on carbon and GHG emission monitoring using machine learning and deep learning models. Table~\ref{tab:ml_models} summarizes the models, methodology, and evaluation metrics used.

\begin{table}[htbp]
\caption{Comparison of ML/DL Models for Carbon Emission Monitoring}
\centering
\scriptsize
\begin{tabular}{|>{\raggedright\arraybackslash}b{2.8cm}|>{\raggedright\arraybackslash}b{2.8cm}|>{\raggedright\arraybackslash}b{5.8cm}|>{\raggedright\arraybackslash}b{2.8cm}|}
\hline
\textbf{Reference} & \textbf{Algorithm} & \textbf{Methodology} & \textbf{Evaluation Metrics} \\
\hline
S. Lee et al., 2020  \cite{b15} & SVM, DNN, GBM (with hyperparameter tuning) & used various ML algorithms to analyze and compare performances for GHG reduction technologies. Explored whether deep learning outperforms traditional models. & MAE, RMSE \\
\hline
N. Lang et al., 2021 \cite{b16} & Deep convolutional neural network (CNN) architecture & The study employs a deep learning framework that integrates optical satellite imagery from Sentinel-2 and LIDAR data from NASA's GEDI mission & Accuracy \\
\hline
L. Scheibenreif et al., 2021 \cite{b17} & ResNet architecture & Utilizes satellite platforms capable of capturing high-resolution imagery which include Sentinel-5P which provide finer spatial resolution compared to moderate-resolution systems & R², MAE \\
\hline
X. Kong et al., 2022 \cite{b18} & BRT & Makes use of a bottom-up approach to estimate carbon emissions, where emissions for each identified industrial heat source (IHS) are calculated based on specific operational characteristics. & Index of agreement (IOA) \\
\hline
S. Zhou et al., 2023 \cite{b19} & CNN & Uses a CNN model to extract carbon emission characteristics from datasets, and it employs two model fusion algorithms, one fully connected layer fusion and feature map fusion, to improve classification accuracy & Accuracy \\
\hline
C. Chen et al., 2024 \cite{b20} & Robust Explainable Encoder-Decoder & A hybrid theoretical framework is employed, combining explainable deep learning algorithms with a focus on multi-scale time series prediction. & R² \\
\hline
R. Gani et al., 2025 \cite{b21} & Linear Regression, KNN, SVM, etc., and XAI & Applies multiple ML models for CO\textsubscript{2} emission prediction and leverages SHAP for explainability, with Linear Regression showing best performance.& Accuracy and R² \\
\hline
\end{tabular}
\label{tab:ml_models}

\vspace{1em}

\begin{multicols}{2}
    \begin{itemize}
      \item[] \textbf{Key:}
      \item[] BRT: Boosting Regression Tree
      \item[] CNN: Convolutional Neural Network
      \item[] DNN: Deep Neural Network
      \item[] GEDI: Global Ecosystem Dynamics Investigation
      \item[] GHG: Greenhouse Gases
      \item[] LIDAR: Light Detection and Ranging
      \item[] MAE: Mean Absolute Error
      \item[] RMSE: Root Mean Square Error
      \item[] R\textsuperscript{2}: Pearson correlation coefficient
      \item[] SVM: Support Vector Machine
      \item[] GBM: Gradient Boosted Machine
    \end{itemize}
\end{multicols}
\end{table}

\ale{Machine learning and deep learning have become powerful tools for carbon and green house gases emission monitoring, with earlier studies setting the foundations for future research. Lee et al. \cite{b15} establish that deep neural network outperform classical models such as Support Vector Machines (SVM) and Gradient Boost Regression Trees (GBRT) due to their ability to model nonlinear emissions dynamics, providing evidence of the ability of deep architectures to meaningfully improve prediction reliability. This insight os expanded by Lang et al.~\cite{b16}, who shift the focus from purely numerical predictors to image-based environmental monitoring and demonstrates the ability of high-resolution Sentinel-2 and Light Detection and Ranging technology to capture spatial varaitions in carbon stock with an accuracy of 86\%, thus \cite{b15} and \cite{b16}, emphasize that deep learning is more effective when paired with remote sensing signals.

Subsequent studies build on this foundation by combining remote-sensing modalities to address limitations in research. Afterward, Scheibenreif et al. \cite{b17} have addressed the limitation of \cite{b16}; specifically, the risk of mission fine-scale emission patterns when only optical imagery is used. By integrating both Sentinel-2 optical data and Sentinel-5P atmospheric column measurements through dual-input ResNet-50 model, they reduce MAE of initial model trained on Sentinel-2 images from 8.06 ± 0.49 µg/m³ to 5.92 ± 0.44 µg/m³ after the inclusion of Sentinel-5P data, demonstrating the benefit of multimodal fusion. Kong et al. \cite{b18} extent this multimodal approach into industrial contexts using Visible Infrared Imaging Radiometer Suite (VIIRS) thermal anomaly data to map emission-intensive industrial heat sources, thus offering support methods for identifying localized carbon emitters. Zhou et al. \cite{b19} further strengthen these insights by building on the progressive shift from single-source, single-model methods toward fully integrated multimodal systems that significantly improves robustness over single-model approaches with a 7\% accuracy gain. 

More recent work focuses not just on detection but on prediction and interpretability, mainly to address the black-box nature of deep learning models. Chen et al. \cite{b20} advance the field by proposing the robust explainable encoder-decoder (REED) deep learning model architecture that combines techniques like Recurrent Neural Network, Convolutional Neural Network, Gated Recurrent Unit, Bidirectional Gated Recurrent Unit to model multi-scale temporal dependencies in carbon emissions, achieving R\textsubscript{2} values of above 0.9. Their use of attention mechanisms begins to address the interpretability gap. Gani et al. \cite{b21} take this further by explicitly applying SHAP to quantify feature contributions across multiple ML models, demonstrating how explainable AI transforms emission predictions into actionable insights. To summarize, these studies explore early deep learning prediction models to spatial and multimodal remote sensing integration to interpretable AI applications that help with laying the foundations for informed decision-making. }

\subsection{Federated Learning for Climate Control}
The selected papers are related to Climate Control using Federated Learning models and methods. The Table~\ref{tab:fed_models} consists of a concise summary of the papers' models, methodology, and evaluation metrics used.

\begin{table}[!t]
\caption{Comparison of Federated Models for Climate Control}
\centering
\scriptsize
\begin{tabular}{|>{\raggedright\arraybackslash}b{3cm}|>{\raggedright\arraybackslash}b{2cm}|>{\raggedright\arraybackslash}b{6.9cm}|>{\raggedright\arraybackslash}b{2.3cm}|}
\hline
\textbf{Reference} & \textbf{Algorithm} & \textbf{Methodology} & \textbf{Evaluation Metrics} \\
\hline
Y. Gao et al., 2020  \cite{b22} & FRL & Framework is divided into two phases: dividing regional monitoring sites into subregions for local model training and then aggregation of local model weights to form a global model & Accuracy \\
\hline
U. P. Chinchole et al., 2021 \cite{b23} & Neural Net & A light neural network trained on a dataset of High Dynamic Range images, which is used to help in estimating the Air Quality Index (AQI) based on image inputs and weather-related features & RMSE \\
\hline
D.-D. Le et al., 2022 \cite{b24} & FedAvg, FedEval, FedSDG & Client will perform local training using their data, and then they will send model parameters back to a central server for aggregation, which will help in creating a global model & Accuracy \\
\hline
T. Cui et al., 2023  \cite{b25} & FedAvg, SARIMA, Bi-LSTM & FL for Decentralized model training with data privacy, SARIMA for Clusters clients by data trends for efficiency, Bi-LSTM for Captures temporal patterns in emissions & MAE, MSE \\
\hline
V. Kulkarni et al., 2024 \cite{b26} & Nested LSTM & FL Framework uses decentralized training for a 30-day window with batch size 8. Clients using ML models for AQI prediction & MSE, MAE, RMSE \\
\hline
\end{tabular}
\label{tab:fed_models}

\vspace{1em}

\begin{multicols}{2}
    \begin{itemize}
      \item[] \textbf{Key:}
      \item[] FedAvg: Federated Averaging
      \item[] FedEval: Federated Evaluation
      \item[] FedSDG: Federated Stochastic Gradient Descent
      \item[] FRL: Federated Regional-Learning
      \item[] LSTM: Long Short-Term Memory
      \item[] MAE: Mean Absolute Error
      \item[] MSE: Mean Square Error
      \item[] RMSE: Root Mean Square Error
      \item[] SARIMA: Seasonal AutoRegressive Integrated Moving Average
    \end{itemize}
\end{multicols}
\end{table}

\ale{Federated Learning has emerged as a promising choice for privacy-preserving environmental sensing. Gao et al. \cite{b22} introduce a Federated Region-Learning Framework in which monitoring sites are grouped into subregions based on geographic proximity and average sensor readings. The model aggregated local client woeghts into the global model and it achieved an accuracy of 78.88\%. This decentralization streategy heps with tackling practical challenges of data sparsity and network constraints and makes it a scalable solution for broad environmental monitoring without centralizing sensitive data.

Further, building on privacy-centric FL, Chinchole et al. \cite{b23} propose a federated neural architecture for real-time air quality index (AQI) prediction using high-dynamic-rane image features and weather attributes. Their work leverages model aggregation without sharing raw image data thus delivering a robust and distributed prediction system with Root Mean Square Error (RMSE) of 23. The approach not only optimizes for accuracy but also maintains low delay during training, thus making it a practical solution for real-time air quality monitoring. In relation, Le et al. \cite{b24} provide a broader system-level investigation by comparing strategies such as Federated Stochastic Gradient Descent (FedSGD) and Federated Averaging (FedAvg) for AQI forecasting. Through Federated Evaluation (FedEval) method they show that although FedSGD is more robust under non-IID conditions, FedAvg can suffer up to a 9\% drop in accuracy which highlights the critical trade-off between communication efficiency and robustness in federated environmental learning.

A conceptually connected line of research applies federated learning to time series carbon emission forcasting with an emphasis on preserving privacy across industrial data. Cui et al. \cite{b25} combine FL with Seasonal AutoRegressive Integrated Moving Average (SARIMA)-based clustering that targets the dual challenges of data privacy and prediction accuracy in big data handling requirements, grouping clients by their emission time-series trends to improve model training efficiency. Their federated Bi-LSTM model, updated via FedAvg, reported a strong reduction in MAE and MSE (by 63.32\% and 79.27\%, respectively) compared to baseline approaches. Meanwhile, Kulkarni et al. \cite{b26} uses a decentralized framework for air quality forecasting that integrates Federated Learning (FL) and Internet of Things (IoT) technologies that aim to improve urban environmental monitoring. The model performance is measured by RMSE, MSE, and MAE, with scores of 15.93, 21.70, and 12.42, respectively, indicating the robust level of predictive accuracy. This paper emphasizes the importance of proper feature selection and client selection strategies in enhancing model efficiency. Together, these studies illustrate a progression from region-based federated sensing to more sophisticated clustering of time series, all while preserving data privacy and improving prediction performance.}

Thus, the inference derived is that the application of these methods helps improve model advancements in the field of carbon emission monitoring and helps policy makers and stakeholders make decisions that aid with solving growing issues of global warming and other environmental challenges, but provided that the field has had years of research, there is still scope to improve understanding and application of federated models to provide global and local level comparisons while incorporating Explainable AI (XAI) to explain the results of such models.

\section{PROPOSED METHODOLOGY}

\begin{figure}[!t]
  \centering
  \includegraphics[width=3 in]{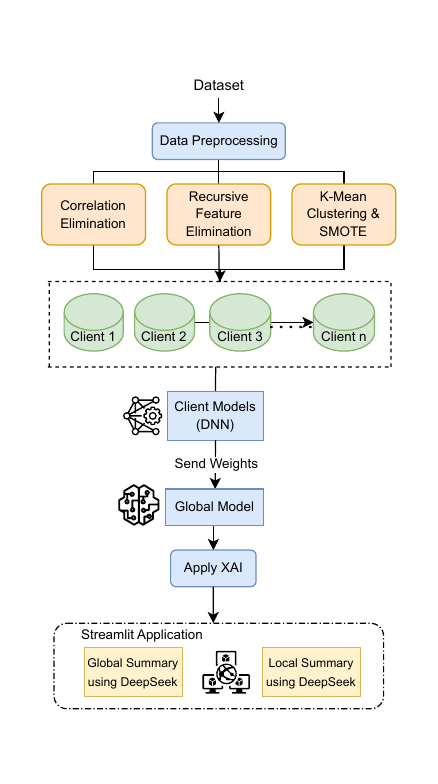}
  \caption{Proposed Model Flowchart}
  \label{fig:flow_arch}
\end{figure}

This section describes the implementation of the proposed model architecture in this paper, including the dataset used and XAI applications. The methodology and data preprocessing are mainly applicable to the dataset used in this research; however, the client building and model implementation can be extended to other datasets after adequate preprocessing for that dataset. The model has been implemented on a Jupyter notebook using Python programming language, TensorFlow, Flower module for federated learning, and SHAP for explainability, and the Streamlit application was programmed on a Python script and run on a local host. Figure~\ref{fig:flow_arch}
gives a visual understanding of the working of the model.

\subsection{Explaining Emissions: A Federated Learning Framework}

\begin{itemize}
\item Data Acquisition and Analysis: Import the dataset into a pandas data frame in Python and understand the different attributes. Understand feature contribution and causes of emission. The method uses unsupervised learning techniques to establish emission classification by K-Means clustering, and uses the emission category column as the target variable.

\item Perform Exploratory Data analysis (EDA). This comprises examining the structure of the data, identifying missing values, and interpreting key features via graphical methods. For this purpose, use matplotlib, plotly, and seaborn as shown in Figure~\ref{fig:plot} and ~\ref{fig:trend}.

\begin{figure}
  \centering
  \includegraphics[width=3.4 in, trim=0 250 0 245, clip]{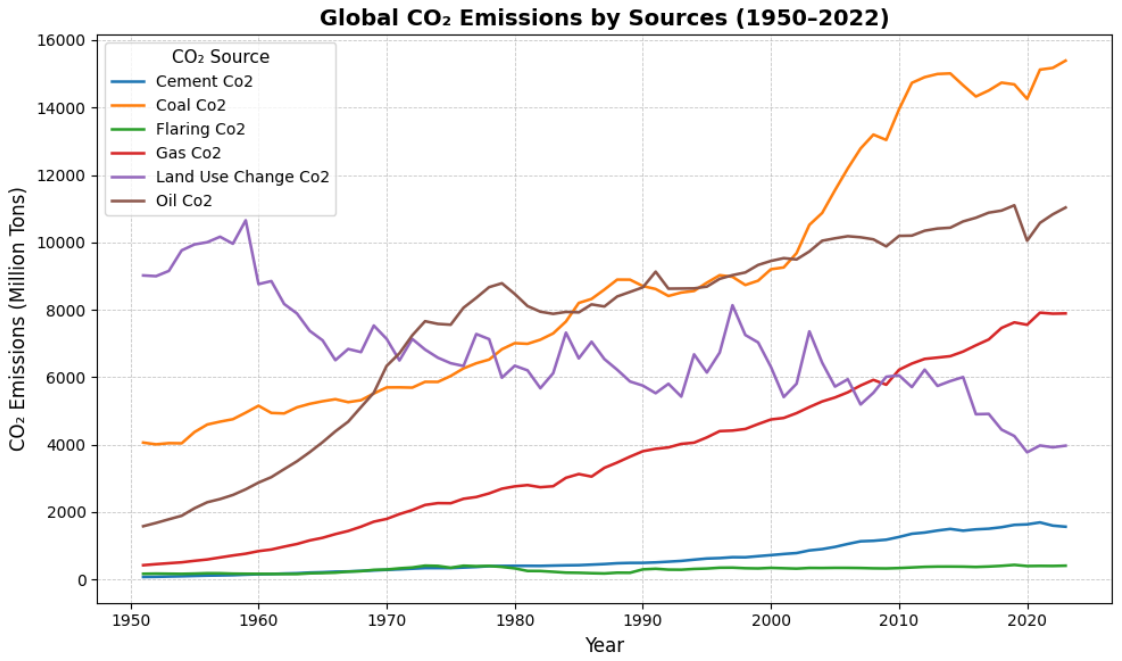}
  \caption{Global CO\textsubscript{2} emissions by Sources obtained from dataset used in~\cite{b27}}
  \label{fig:plot}
\end{figure} 

\begin{figure}[!t]
  \centering
  \includegraphics[width=3.4 in, trim=0 250 0 245, clip]{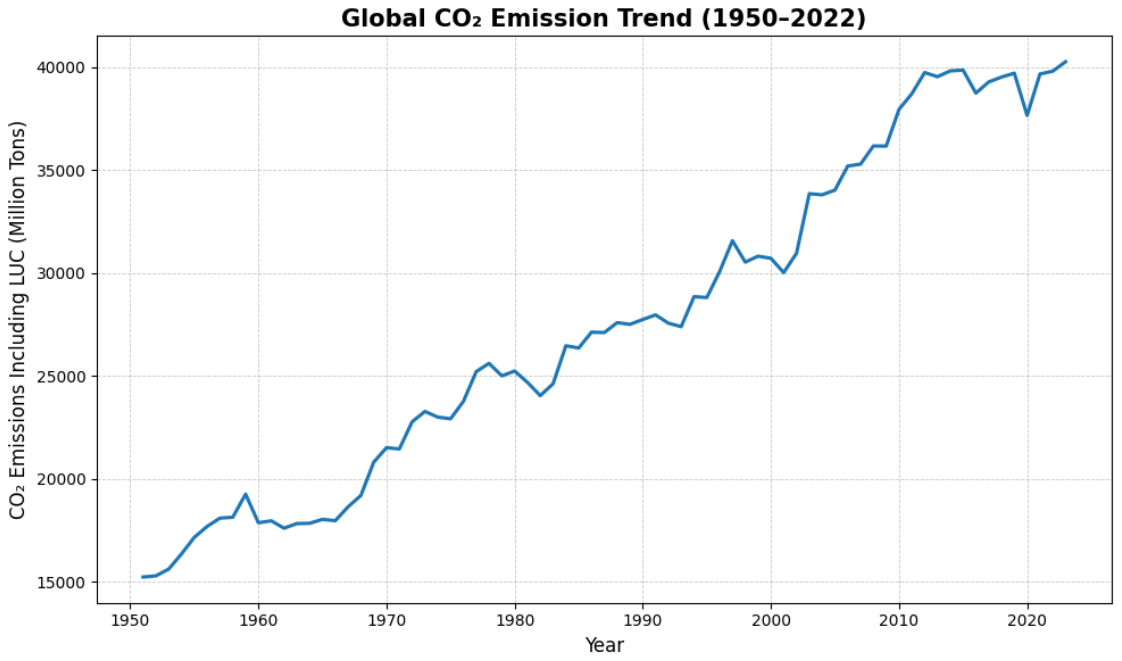}
  \caption{CO\textsubscript{2} growth from 1950-2022, from the dataset used in~\cite{b27}}
  \label{fig:trend}
\end{figure}

\item Data Preprocessing: This step involves using interpretation from analysis and handling missing data, encoding categorical features to ensure adequate and consistent information. We apply backward and forward fill imputation methods to handle missing values, drop unnecessary columns with more than 50\% missing values, and drop rows that are irrelevant to research.

\item Feature Selection: Using feature selection methods such as correlation analysis to see the influence of each feature on the target variable and choose the most significant features to reduce model complexity using recursive feature elimination can help obtain only the required features.

\item Model Training \& Evaluation: The final step includes applying unsupervised techniques like K-Means to categorize similar emission metrics into categories and then use that as a target variable to build supervised models that give good accuracy to develop federated learning models at the client and global level.
  
\item Explainability: Apply explainability at the client level and the global level to understand which features are relevant at the client level as compared to the global level established under federated learning to derive useful insights for decision making.

\item Federated Model Evaluation: The model's performance is evaluated using Accuracy, Mean Absolute Error (MAE), Mean Squared Error (MSE), and Root Mean Squared Error (RMSE), which measure how well the model’s predictions align with the actual values.
\end{itemize}
.

\subsection{Dataset Used}

The dataset used in this study is the OWID-CO\textsubscript{2} dataset from Our World in Data \cite{b27}, and it provides a comprehensive record of carbon emissions and related environmental indicators across countries over time. The dataset is mainly used to support global research, policy planning, and climate action by offering country-specific data on CO\textsubscript{2} emissions along with energy consumption and economic indicators. It is particularly useful for understanding trends, identifying high-emission causing factors, and developing explanatory models to support climate-related decisions.

The dataset includes both direct and indirect factors that contribute to emissions and can be used to understand emission intensities and relationships with industrialization, population, and energy usage. Some of the factors listed in the dataset include: country, year, population, GDP, co2\_including\_luc etc., a total of  79 features and approximately 50,000 rows of data, out of which, for relevance, we only consider data past 1950 and of countries that have significant GDP that indicate emission extent. The graphs in this paper are built using this data source.

\subsection{Data Preprocessing}

In order to ensure that the dataset is adequately formatted and null values are handled to avoid any deviations and get reliable results, the paper uses a series of data preprocessing steps. This process uses Python modules such as Pandas, Numpy, matplotlib, and other libraries. Initially, load the dataset into a dataframe using Pandas and check for missing values and data inconsistencies in the numeric columns. After analyzing discrepancies that need to be handled, preprocessing is carried out. Firstly, choose data for each country after 1950 to ensure trend identification during and after industrialization, when emissions metrics were more relevant to derive actual insights. 

Following this, the process involves handling null values wherein numeric columns with missing values are filled using backward or forward fill imputation \cite{b28} methods based on the existence of their previous or following values for each country, specifically to avoid filling in missing values of another country, which would be a considerable deviation. The columns with null values exceeding about 50\% of all their values are dropped as these columns have more imputed information than the actual values and can cause bias or errors. The remaining smaller portion of null values is filled with 0 to standardize and ensure maximum information retention. Additionally, all categorical values are also label encoded to ensure models can work consistently and identify any relation with the categorical columns of the dataset.

\begin{figure}[!t]
  \centering
  \includegraphics[width=3.35 in, trim=25 240 0 220, clip]{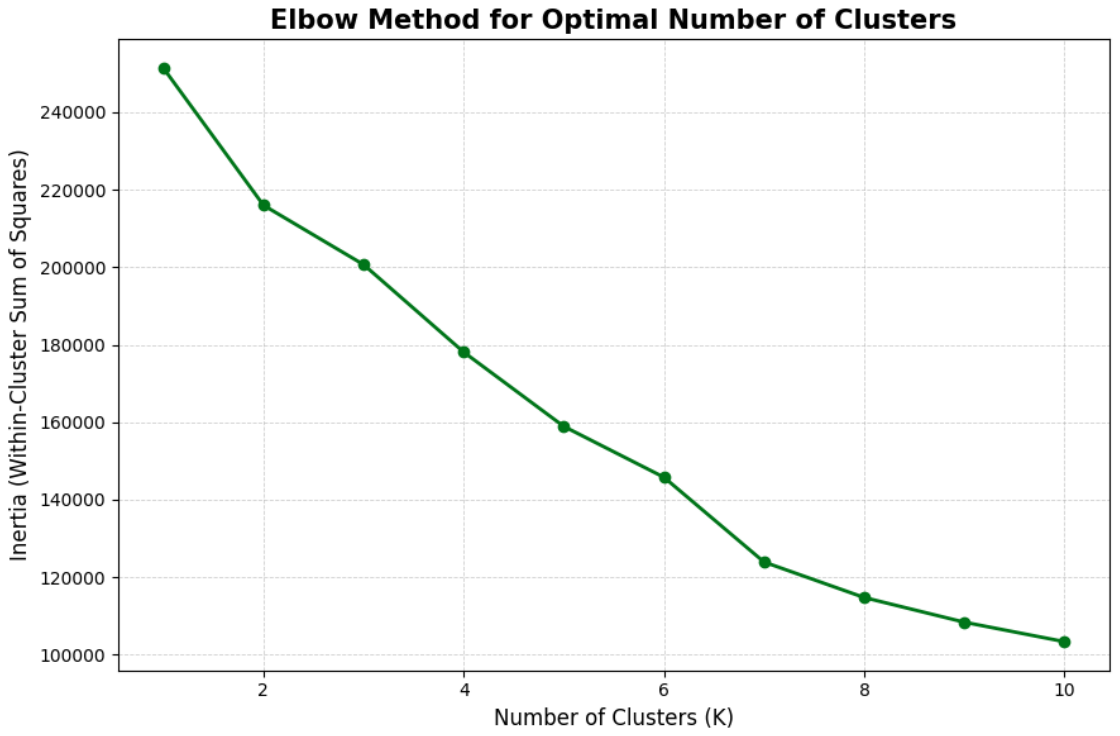}
  \caption{Elbow method to find optimal number of clusters}
  \label{fig:elbow_method}
\end{figure}

\begin{figure}[!t]
  \centering
  \includegraphics[width=3.45 in,trim=25 250 0 250, clip]{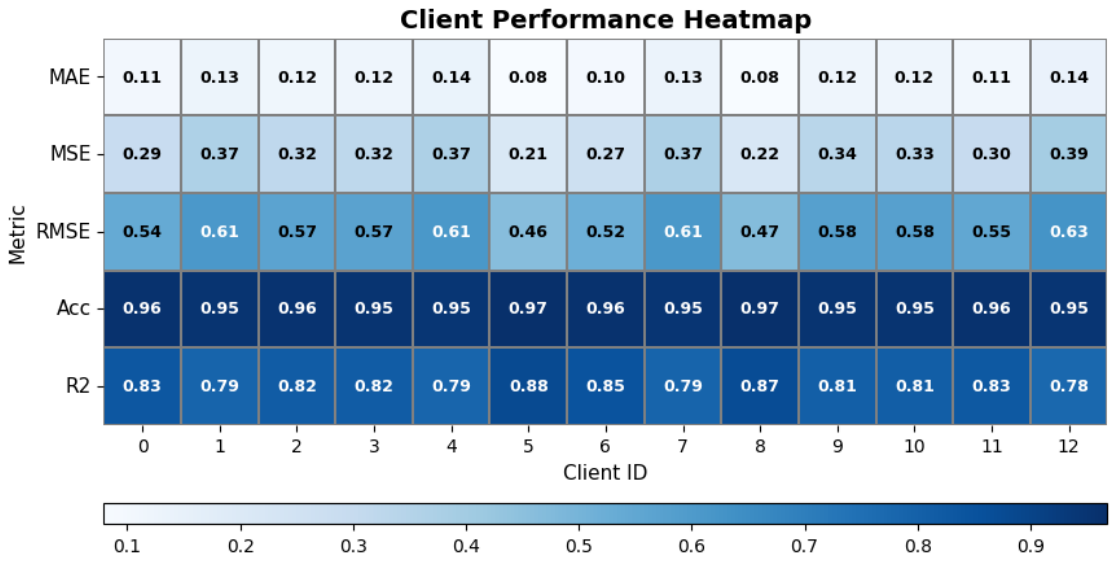}
  \caption{Per Client Performance}
  \label{fig:client}
\end{figure}

These steps are followed by data analysis to understand feature dependencies, trends in emissions, and check for correlation between features, which is visualized using a correlation matrix. This is followed by applying recursive feature elimination to choose the best 20 features out of the remaining features in the dataset after data preprocessing and dropping irrelevant features. Once the required attributes are obtained from the process, it is used as input to build classifications based on shared similarities using clustering algorithms. Here, we use K-Means Clustering, wherein similar data points would be grouped together to form K classes.  The ideal number of classes to be produced after K-Means Clustering is given by the Elbow Method \cite{b29}, as shown in Figure~\ref{fig:elbow_method}. Although 6 seems to be the optimal point, when experimentally applying it, the smallest class has only 1 sample, which makes taking 5 as the number of cluster classes more viable. The classes produced are stored as a new column in the dataset, named emission\_categories, and show characteristics that range from very low emissions to high emissions based on the analysis of cluster centers. This enables XAI to be applied later to understand the emission behavior of a region or country. 

Following this, the emission\_categories column is treated as the target variable, and the clients are built for the federated model. For this purpose, the count of the classes in emission\_categories is retrieved to check for class imbalance and it is recognized that some classes contain huge data samples while others have limited samples which would effect model training when clients have classes in disproportionate sizes, especially when building a federated model as the global model only receives weights from client models which could heavily represent results from large classes and not learn enough patterns about the smaller samples. Thus, the imbalance is handled by building equally representative clients utilizing Synthetic Minority Over-sampling Technique (SMOTE) \cite{b30}. However, it is to be noted that before building clients, a part of the data is stored as test data, untouched by any data balancing algorithms to ensure legitimate results during evaluations. Following this, each client is built to contain 2500 samples with 500 samples of each class in every client, wherein the large classes are stratified-split to give 500 samples per client, and the smaller classes are up-sampled using SMOTE in each client to ensure proper information gain from the smaller class, which helps with representation, variance capture, and generalizability of all classes. After the dataset is processed this way, 13 clients are obtained in the current context as per the format suggested for each client. Each client's performance is given by metrics in Figure~\ref{fig:client}.

\begin{algorithm}[!t]
\caption{Federated Model Training and Explainability for CO$_2$ Emission Analysis}
\begin{algorithmic}[1]
\STATE \textbf{Input:} OWID CO$_2$ dataset
\STATE \textbf{Output:} Trained global model with SHAP-based policy insights

\STATE \textbf{Step 1: Load and Filter Data}
\STATE Load the CO$_2$ emissions dataset and analyze
\STATE \textbf{Step 2: Handle Missing Values}
\FOR{each numeric column}
    \IF{missing values $>$ 50\%}
        \STATE Drop the column
    \ELSE
        \IF{column is numeric}
            \STATE Apply forward and backward fill grouped by country
        \ENDIF
        \STATE Fill remaining missing values with zero
    \ENDIF
\ENDFOR

\STATE \textbf{Step 3: Data Encoding and Cleanup}
\STATE Label-encode categorical columns
\STATE Remove highly correlated features

\STATE \textbf{Step 4: Feature Engineering}
\STATE Compute correlation matrix
\STATE Apply Recursive Feature Elimination (RFE) to select top predictive features

\STATE \textbf{Step 5: Clustering for Emission Categories}
\STATE Apply K-Means clustering
$k$
\STATE Assign resulting cluster labels as the new target variable (\texttt{emission\_category})

\STATE \textbf{Step 6: Model Architecture Setup}
\STATE Define neural network with ReLU-activated hidden layers and Softmax output
\STATE Set loss to \texttt{sparse\_categorical\_crossentropy} and optimizer to Adam

\STATE \textbf{Step 7: Federated Learning Setup}
\FOR{each client}
    \STATE Train local model on client-specific data
    \STATE Send updated local model weights to the Flower aggregator
\ENDFOR
\STATE Aggregate global weights for 5, 10, and 15 FL rounds

\STATE \textbf{Step 8: Evaluation}
\STATE Evaluate the global model using Accuracy, Mean Absolute Error (MAE), 
      Mean Squared Error (MSE), and Root Mean Squared Error (RMSE)

\STATE \textbf{Step 9: Explainability Integration}
\STATE Apply SHAP for both global and local interpretability
\STATE Use the DeepSeek API to summarize SHAP-based policy insights

\STATE \textbf{Step 10: Streamlit App Deployment}
\STATE Provide country selection through a dropdown menu
\STATE Display global and local SHAP plots
\STATE Present personalized and general policy recommendations

\end{algorithmic}
\end{algorithm}

This marks the end of the summary of dataset processing before model training. Algorithm 1 depicts the flow of the proposed model.

\subsection{MODEL PREPARATION AND IMPLEMENTATION}

\begin{figure}[htbp]
  \centering
  \includegraphics[width=0.6\textwidth]{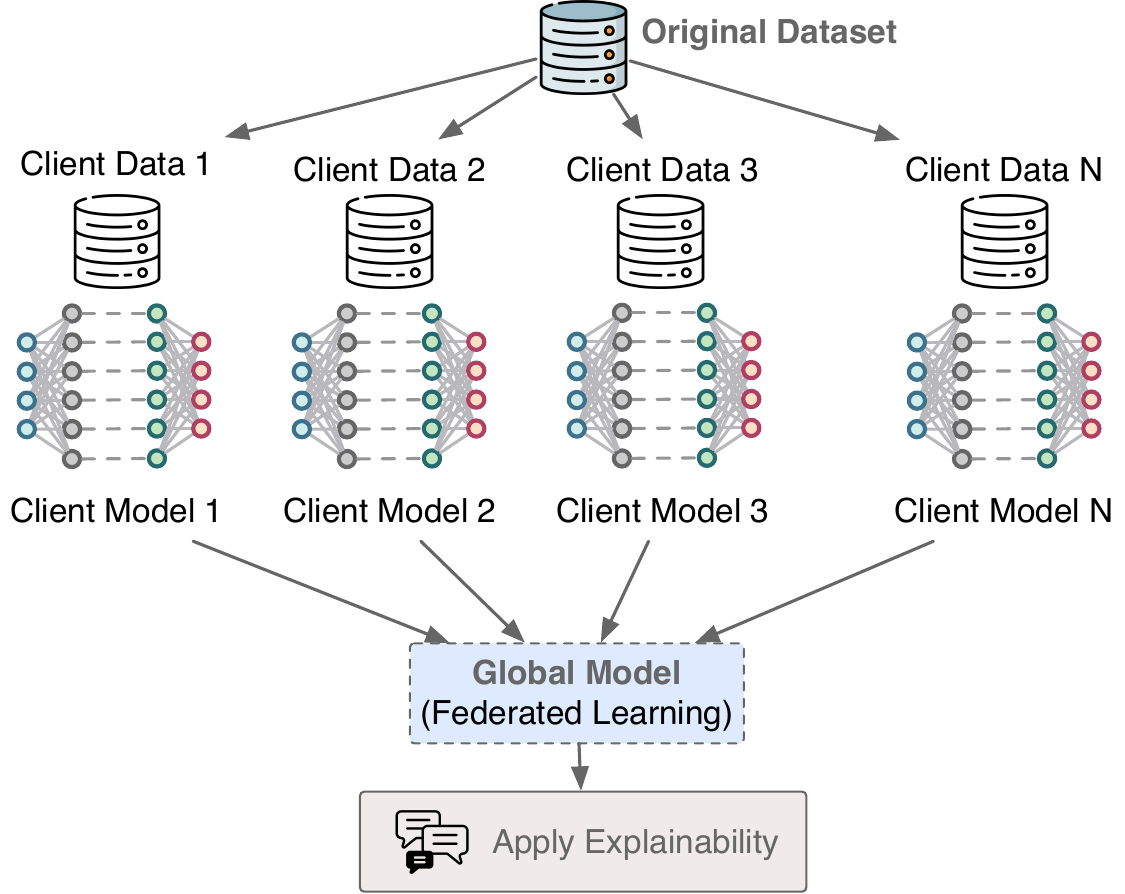}
  \caption{Federated Model Architecture}
  \label{fig:fed_model}
\end{figure}

The model preparation includes testing out multiple Machine Learning models to choose the right fit that is compatible with a federated learning model. The emission\_category column generated by K Means clustering is treated as the target column, as mentioned. Using the Tensorflow module, a simple deep neural net (DNN) architecture was chosen as a good model to incorporate into federated learning \cite{b31}. The neural net model consisted of 3 layers, the first two using the ReLU activation function and the last layer using the Softmax activation function since the target variable is categorical.  The model uses Adam optimizer with a learning rate of 0.001 and loss function of sparse\_categorical\_crossentropy. Next, the Flower framework in Python is employed to implement the Client class. This class defines functions for constructing the client model, retrieving parameters to send weight updates, and fitting the model on the client’s local data, thereby enabling the global model to learn, as illustrated in Figure~\ref{fig:fed_model}.

\begin{figure}
  \centering
  \includegraphics[width=3.45 in, trim=25 240 0 220, clip]{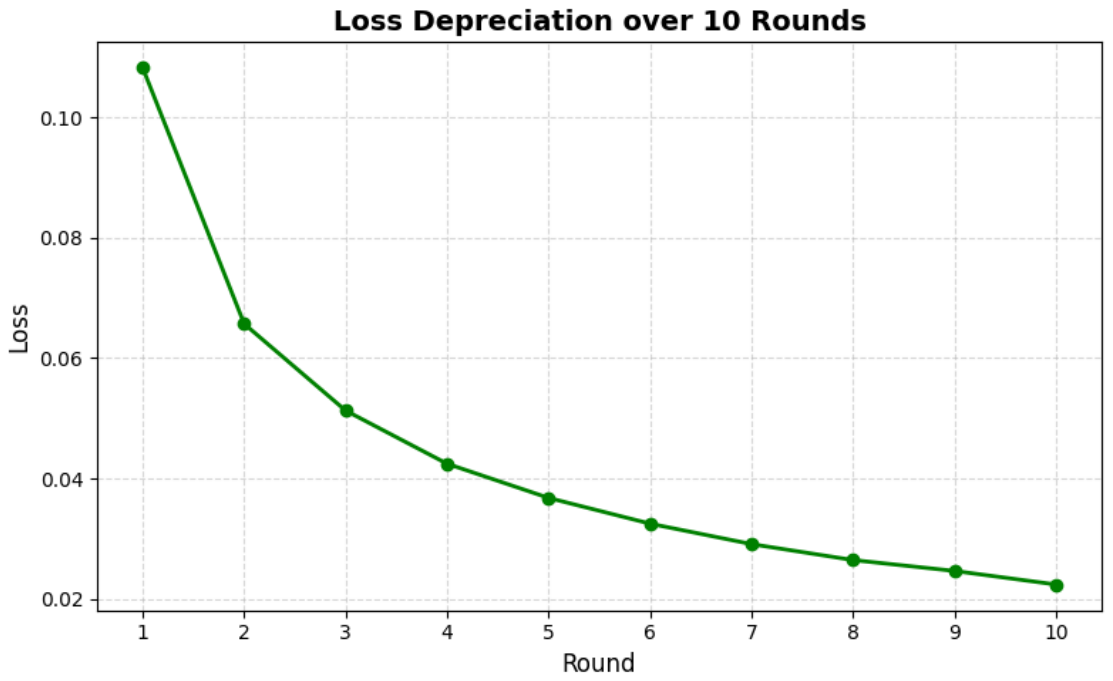}
  \caption{Loss depreciation per round (10 rounds)}
  \label{fig:loss}
\end{figure}

The strategy used for the Federated model is to aggregate the weights from client models to build the global model. Since the clients are prepared, the required functions are built, and a strategy is chosen. Using this setup, the federated learning simulation is carried out, wherein the clients are used to send weights to the federated model for each round of the simulation to learn patterns without actually seeing the data, and as an outcome, achieve a privacy-preserving model. After the federated learning model simulation, the loss depreciation each round of learning should show a gradual decreasing trend to depict a well learning model; the results of the same are as shown in Figure~\ref{fig:loss}.

\subsection{Explainability Application}

\begin{figure}[htbp]
  \centering
  \includegraphics[width=0.65\columnwidth]{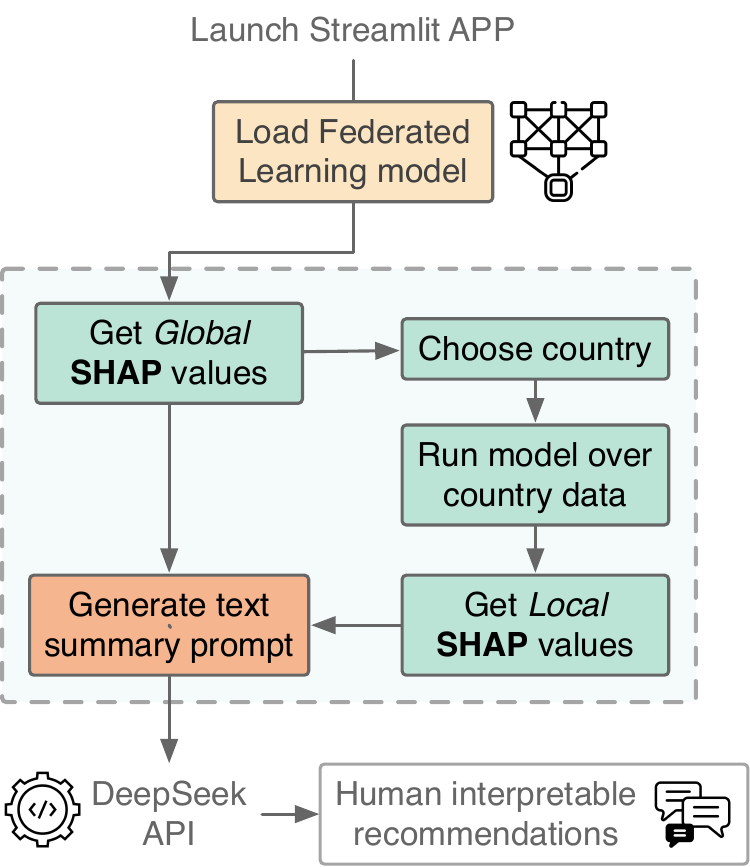}
  \caption{Application Flowchart}
  \label{fig:exp}
\end{figure}

Explainable AI is applied after model building to understand why the model predicts a particular class for given data. For this section, SHAP is applied to identify feature importance for classification both globally and locally. This is integrated into a Streamlit application to summarize SHAP results into human-understandable text using the DeepSeek chatbot model. The app consists of two tabs: one for an overall global summary and the other to choose a country, in which the app internally retrieves that country's data from the dataset and runs the model on it to provide insights. The Framework of the implementation is shown in Figure~\ref{fig:exp}. 

\begin{figure}[htbp]
  \centering
  \includegraphics[width=3.3in, trim=0 250 0 0, clip]{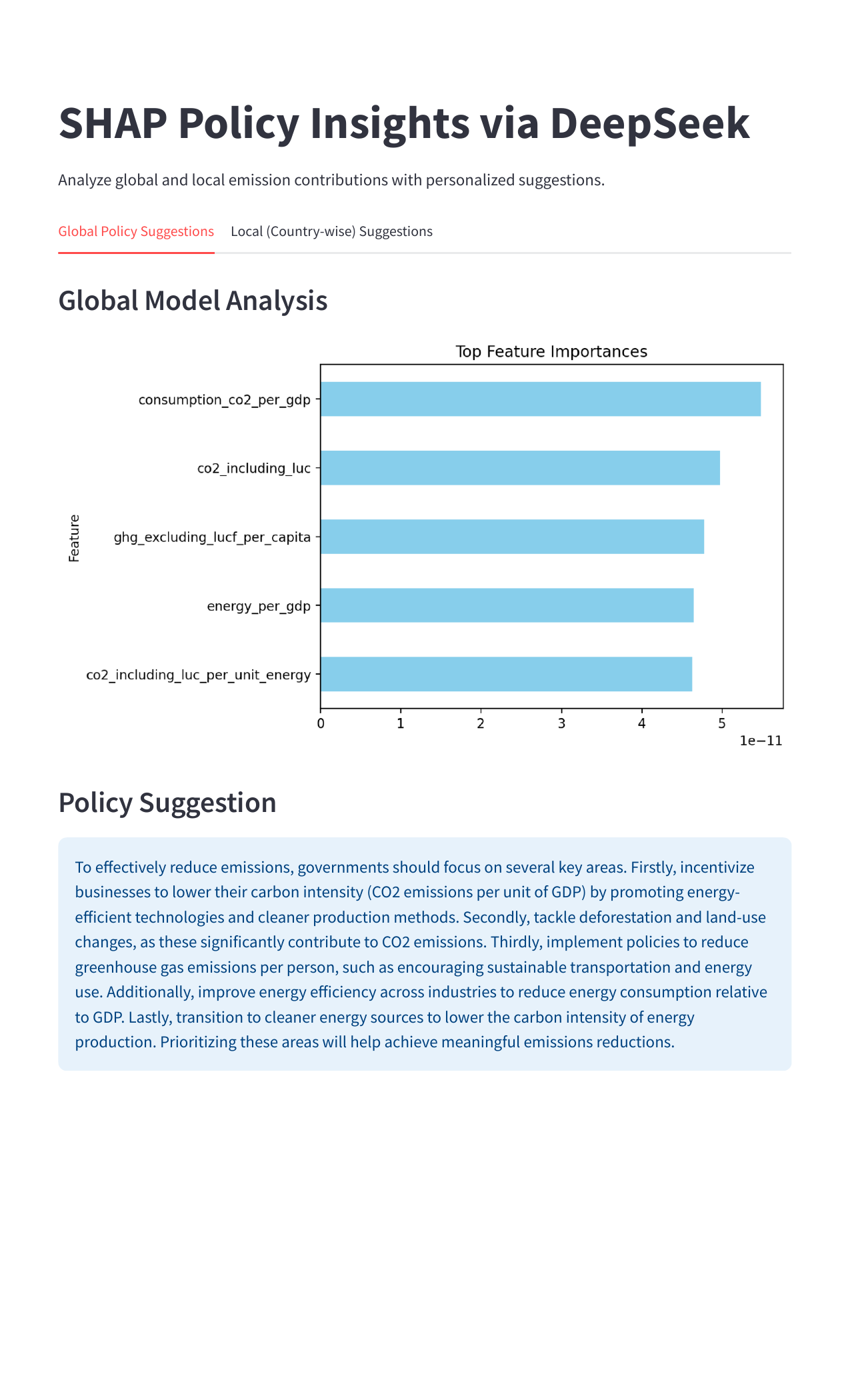}\\[2mm]
  \includegraphics[width=3.3in, trim=0 210 0 0, clip]{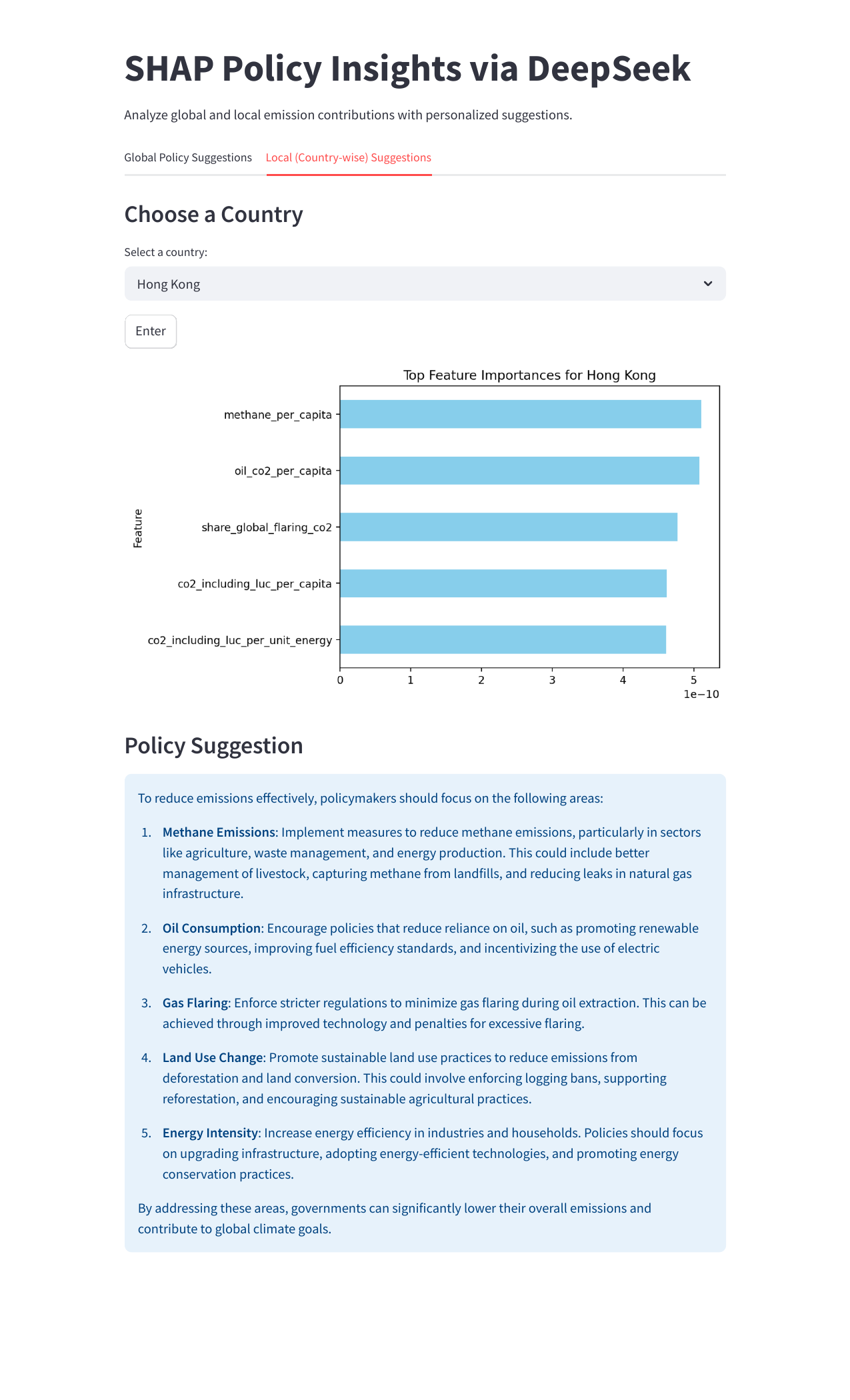}\\
  \caption{Streamlit Application Demo.}
  \label{fig:stm}
\end{figure} 

\begin{figure}[htbp]
  \centering
  \includegraphics[width=3.3in, trim=0 210 0 0, clip]{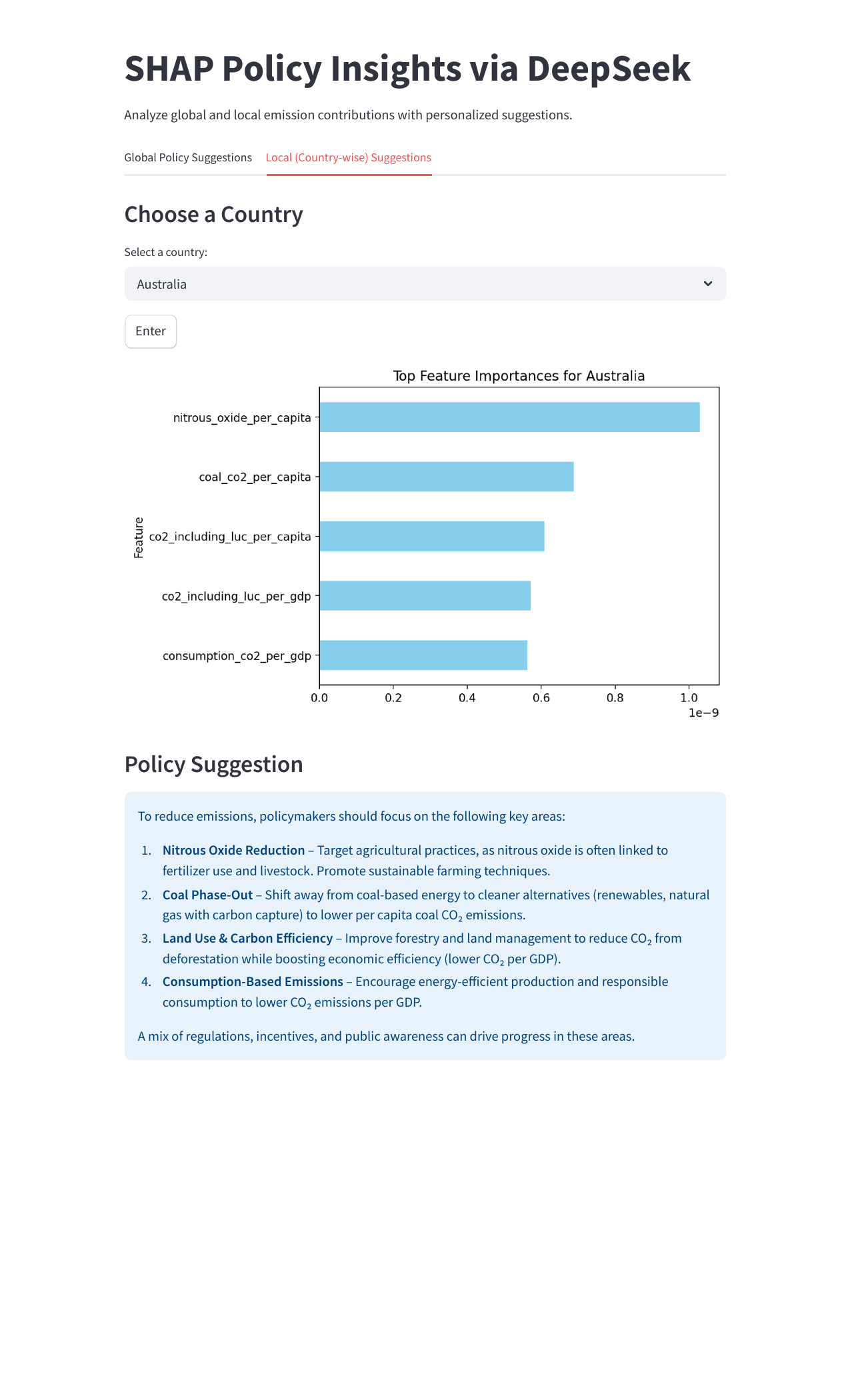}\\
  \includegraphics[width=3.3in, trim=0 210 0 0, clip]{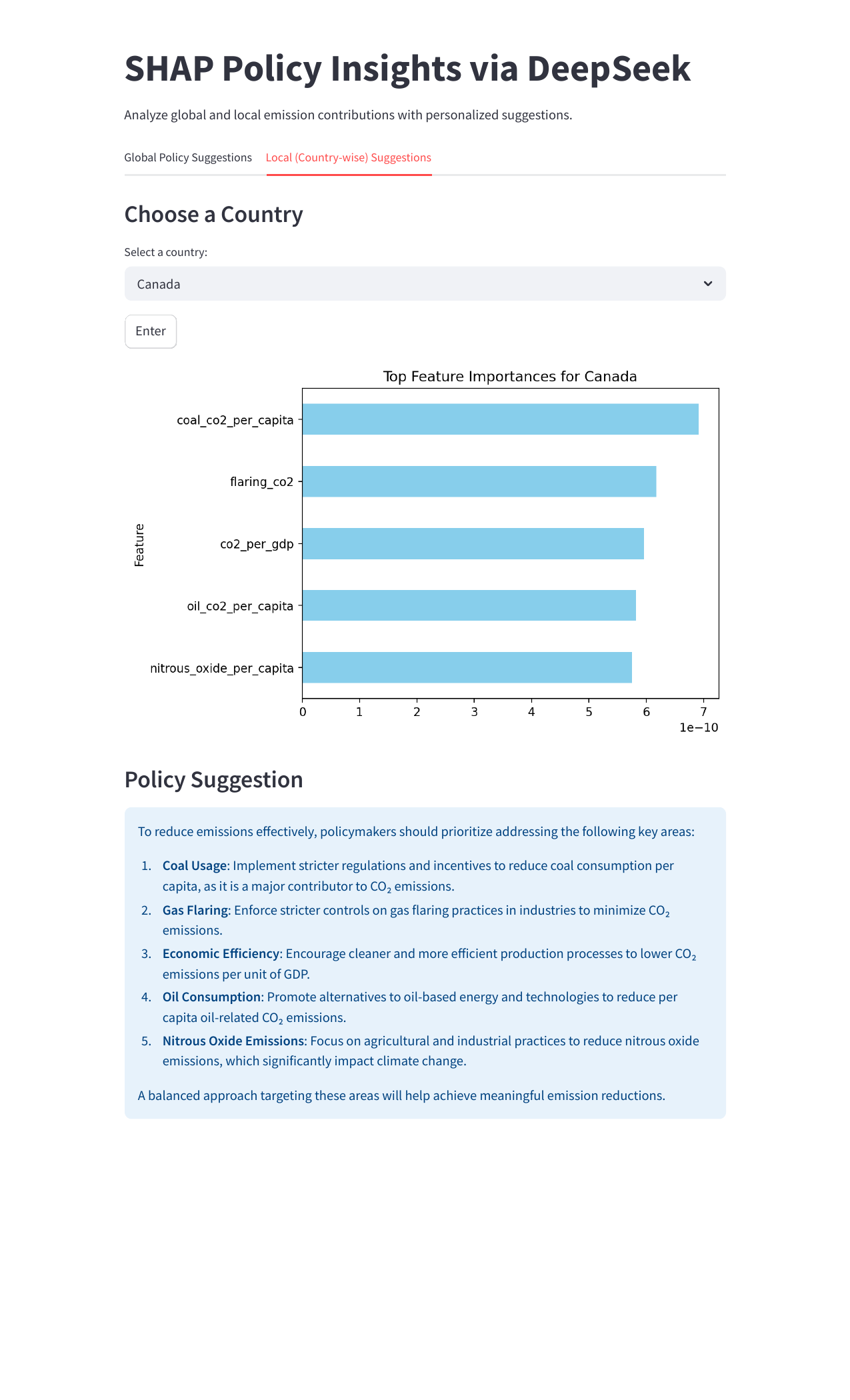}\\
  \caption{Streamlit Application Demo.}
  \label{fig:stm2}
\end{figure} 

The global model is saved and is loaded in the Streamlit file, wherein a DeepSeek chatbot model is used via an API key that receives the given prompt with a text input of SHAP values to return a text summary with areas of focus or interest that policy makers and stakeholders must consider for adequate and reliable carbon emission monitoring. Figure~\ref{fig:stm} and  ~\ref{fig:stm2} show a demo of the application. In the local tab of the Streamlit app, the user can choose a country to generate a policy recommendation, wherein the SHAP plot is generated after the selection. The user can view the top 5 contributing features in the SHAP summary plot, and simultaneously, these SHAP values are sent to the Chatbot as a short text summary prompt for policy generation via its API, which is displayed as human-understandable text responses for policy support to the user

\section{Results \& Discussion}

\begin{figure}[htbp]
  \centering
  \includegraphics[width=3.2 in,, trim=200 200 200 200, clip]{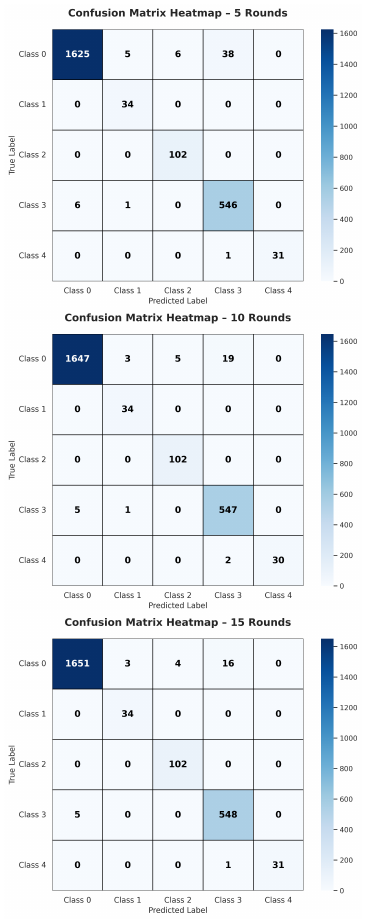}
  \caption{Confusion Matrix for 5, 10, 15 rounds of federated learning simulation}
  \label{fig:conf}
\end{figure} 

The federated model is evaluated by using the test data obtained during train-test split. The dataset was initially divided such that each class had at most 20\% representations for the testing set from the initial dataset before SMOTE and client building to ensure relevant testing representation. 
We use the following metrics to evaluate federated learning models as:
\begin{align}
\text{Accuracy} & = \frac{\text{Number of correct predictions}}{\text{Total number of predictions}}\:,
\label{eq:accuracy} \\
R^2 & = 1 - \frac{\sum_{i=1}^{n}(y_i - \hat{y}_i)^2}{\sum_{i=1}^{n}(y_i - \bar{y})^2}\:,
\label{eq:r2} \\
\text{MAE} & = \frac{1}{n} \sum_{i=1}^{n} |y_i - \hat{y}_i|\:,
\label{eq:mae} \\
\text{MSE} & = \frac{1}{n} \sum_{i=1}^{n} (y_i - \hat{y}_i)^2\:,
\label{eq:mse} \\
\text{RMSE} & = \sqrt{ \frac{1}{n} \sum_{i=1}^{n} (y_i - \hat{y}_i)^2 }\:.
\label{eq:rmse}
\end{align}
The federated model simulation was performed for 5, 10, and 15 rounds to compare performances as shown in Table~\ref{tab:metrics_comparison}.

\begin{table}[htbp]
\centering
\caption{Performance Metrics Across Federated Rounds}
\label{tab:metrics_comparison}
\begin{tabular}{|c|c|c|c|}
\hline
\textbf{Metric} & \textbf{5 Rounds} & \textbf{10 Rounds} & \textbf{15 Rounds} \\
\hline
MAE & 0.0635 & 0.0372 & 0.0313 \\
\hline
MSE & 0.1795 & 0.1023 & 0.0873 \\
\hline
RMSE & 0.4237 & 0.3198 & 0.2954 \\
\hline
Accuracy & 97.62 & 98.54 & 98.79 \\
\hline
R\textsuperscript{2} Score & 0.8981 & 0.9419 & 0.9505 \\
\hline
Time & 2min & 4min & 6min \\
\hline
\end{tabular}
\end{table}

\begin{figure}[htbp]
  \centering
  \includegraphics[width=3.45 in,trim=25 200 0 200, clip]{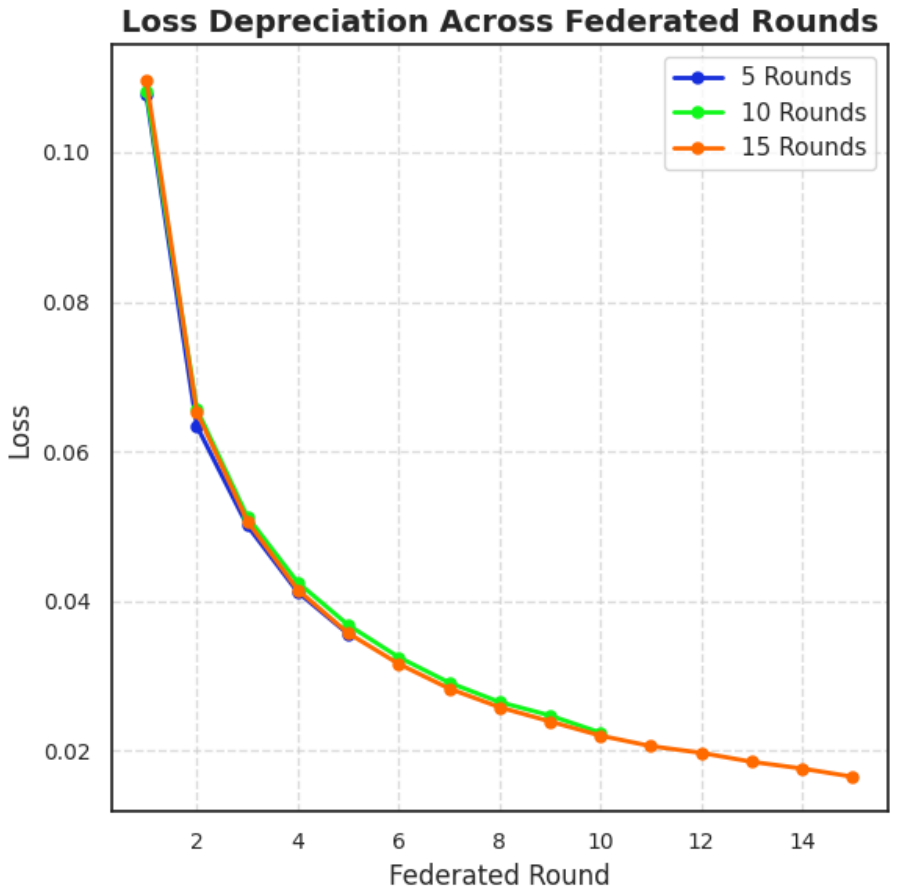}
  \caption{Loss depreciation by rounds}
  \label{fig:depre_r}
\end{figure} 

\begin{figure}[htbp]
  \centering
  \includegraphics[width=3.3 in, trim=25 225 0 225, clip]{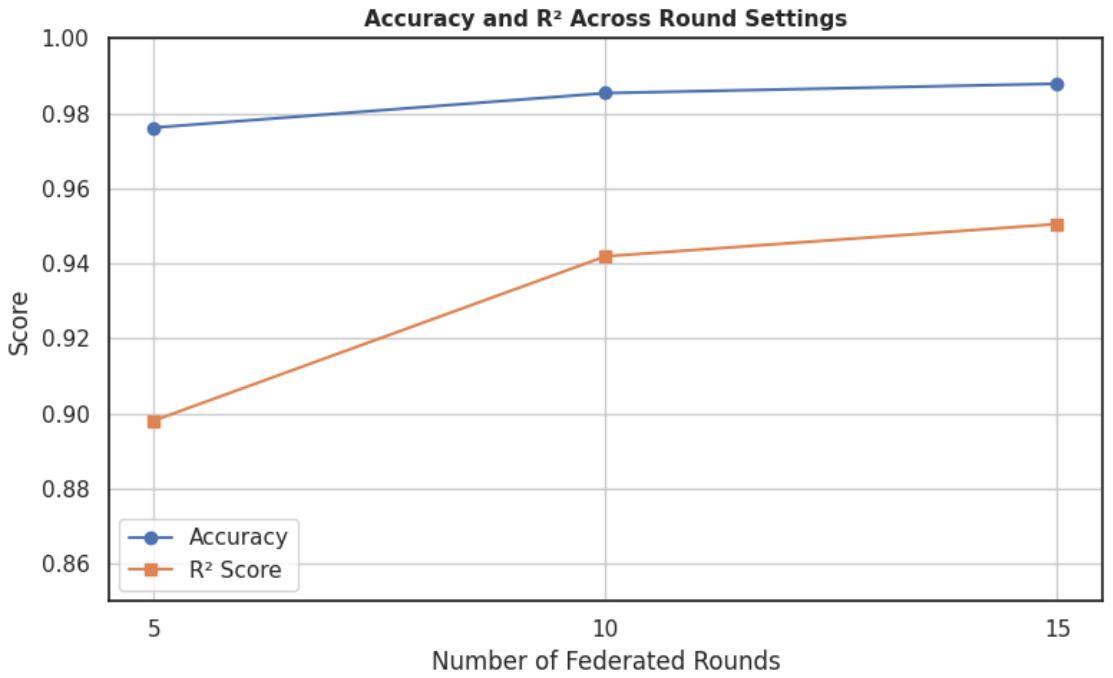}
  \caption{Model performance comparison for 5,10,15 rounds respectively}
  \label{acc_r2}
\end{figure} 

The federated learning simulation for 15 rounds gave the best results, achieving an accuracy score of 98.79\% and an R$^2$ score of 0.95, despite having slightly higher running time at 6 minutes as compared to 10 rounds and 5 rounds at 4 and 2 minutes. In terms of precision, recall, and F1-score, the model works well for all classes, with their values ranging above 0.95. Figure~\ref{fig:conf} shows the confusion matrix of correctly predicted labels in 5, 10, and 15 rounds of simulation, respectively, and Figure~\ref{fig:depre_r} shows the loss depreciation with increasing rounds.

\subsection{MAE, MSE, and RMSE Scores}
From Table~\ref{tab:comp}, we have observed that our proposed framework achieves an MAE score of 0.0313, 0.0873 for MSE, and 0.2954 for RMSE, which indicates a well-performing model. A significant improvement is observed compared to the state-of-the-art models. 

\begin{table}[t]
\caption{Performance Comparison}
\centering
\scriptsize
\begin{tabular}{|p{1.8 cm}|p{2.6 cm}|p{2.3 cm}|}
\hline
\textbf{Metric} & \textbf{V. Kulkarni et al., 2024 \cite{b26}} & \textbf{Proposed Model} \\
\hline
Algorithm Used & Nested LSTM and FL & Deep Neural Net and FL \\
\hline
MAE & 12.42 & 0.0313 \\
\hline
MSE & 21.70 & 0.0873 \\
\hline
RMSE & 15.93 & 0.2954 \\
\hline
\end{tabular}
\label{tab:comp}
\end{table}

The additional application of Explainability and integration with a Chatbot,  not present in current state-of-the-art models, makes it easy to translate technical understanding into human-interpretable insights. The current state-of-the-art research, referring to \cite{b26}, uses Explainability on a single model structure and summarizes the results via a SHAP summary plot, but does not convert these plots into a textual response for ease of understanding. The contribution of this paper is to generate the summary plots at both global and local levels and generate text summaries via a Chatbot API using SHAP values, along with the plots for ease of understanding policy decisions without the need to extensively analyze the plots produced. 

\begin{figure}[htbp]
  \centering
  \includegraphics[width=3.3 in, trim=26 241 1 241, clip]{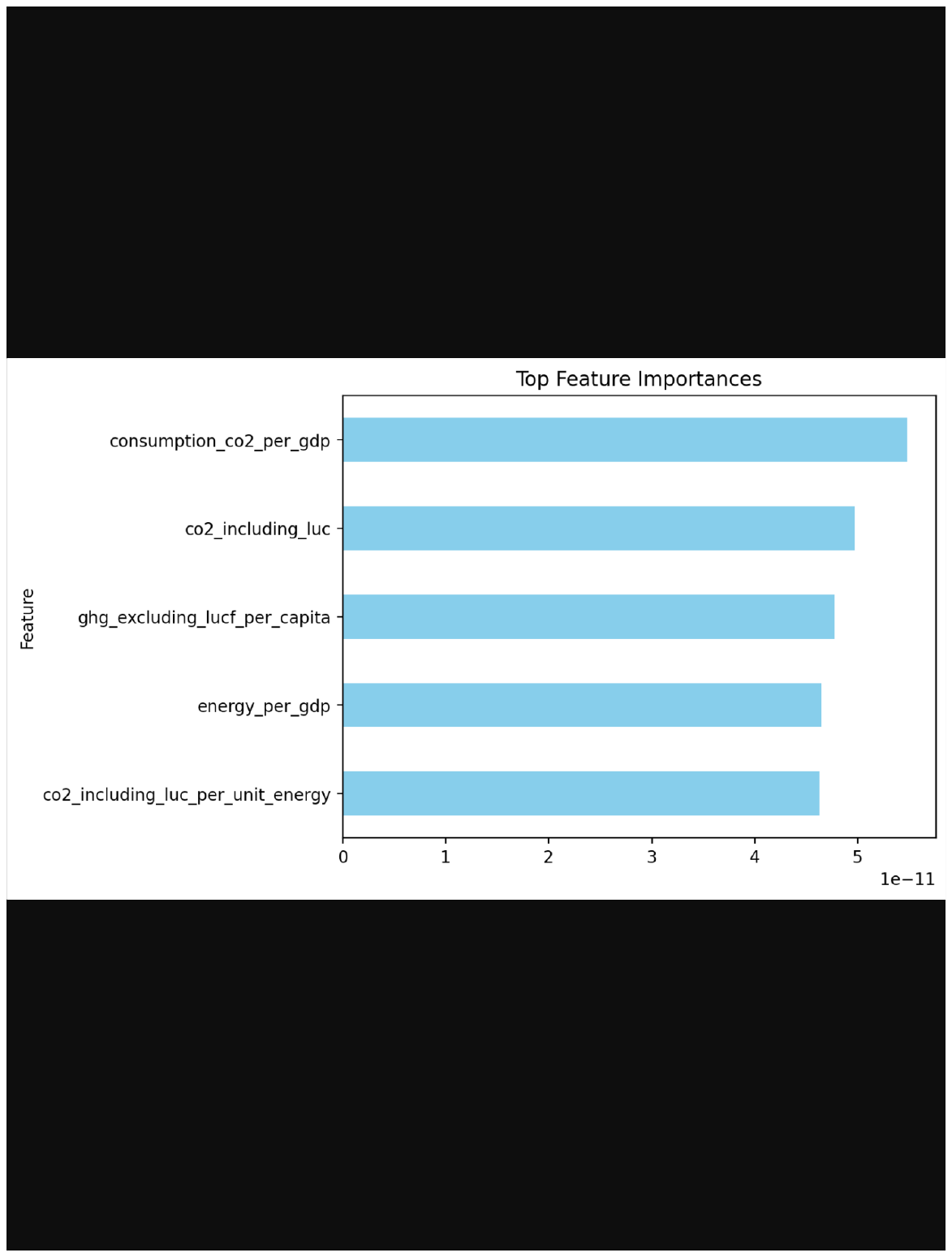}
  \caption{SHAP summary plot for Top 5 features - Global level}
  \label{fig:gshap}
\end{figure} 

\begin{figure}[htbp]
  \centering
  \includegraphics[width=3.3in, trim=26 241 1 241, clip]{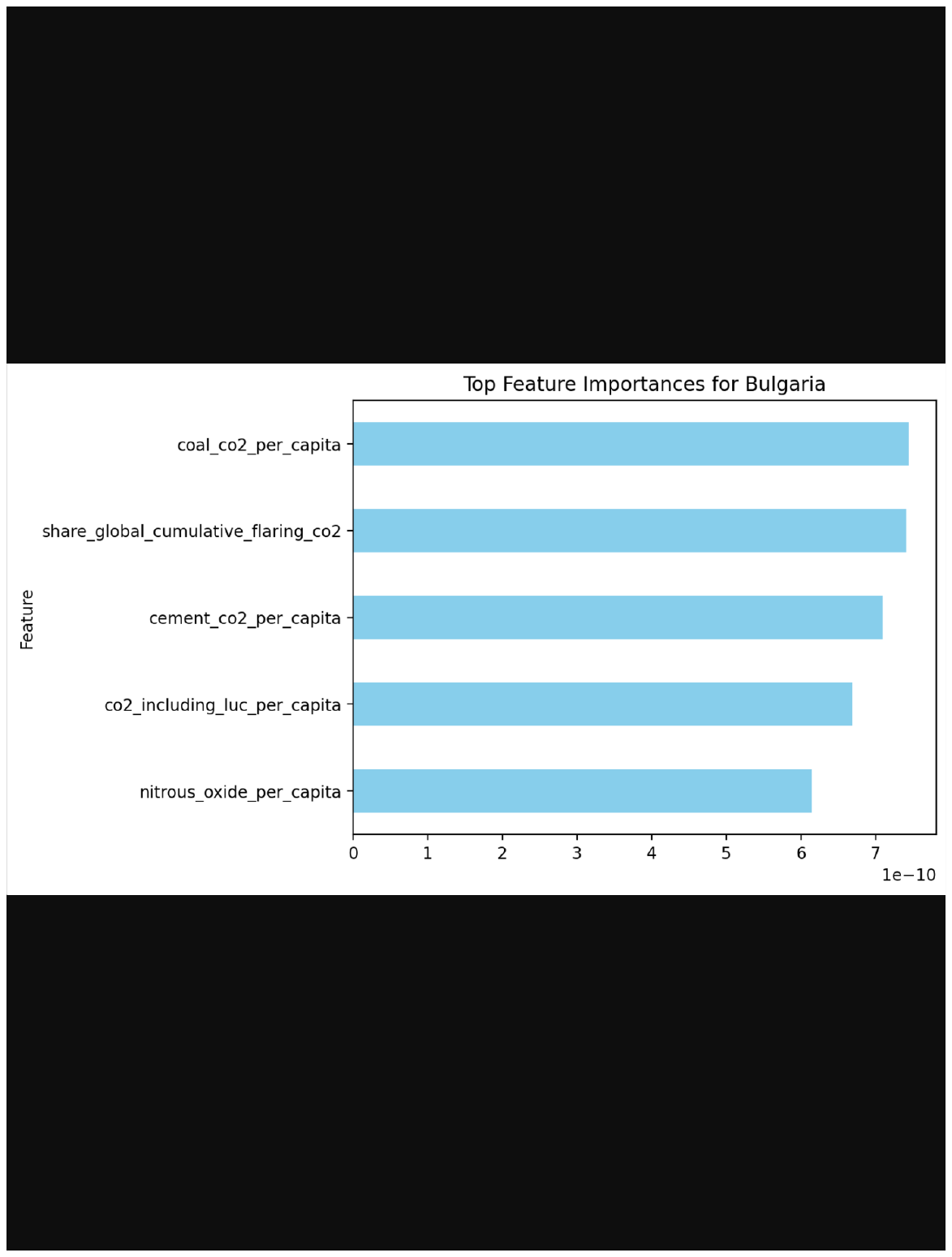}\\[2mm]
  \includegraphics[width=3.3in, trim=26 230 1 230, clip]{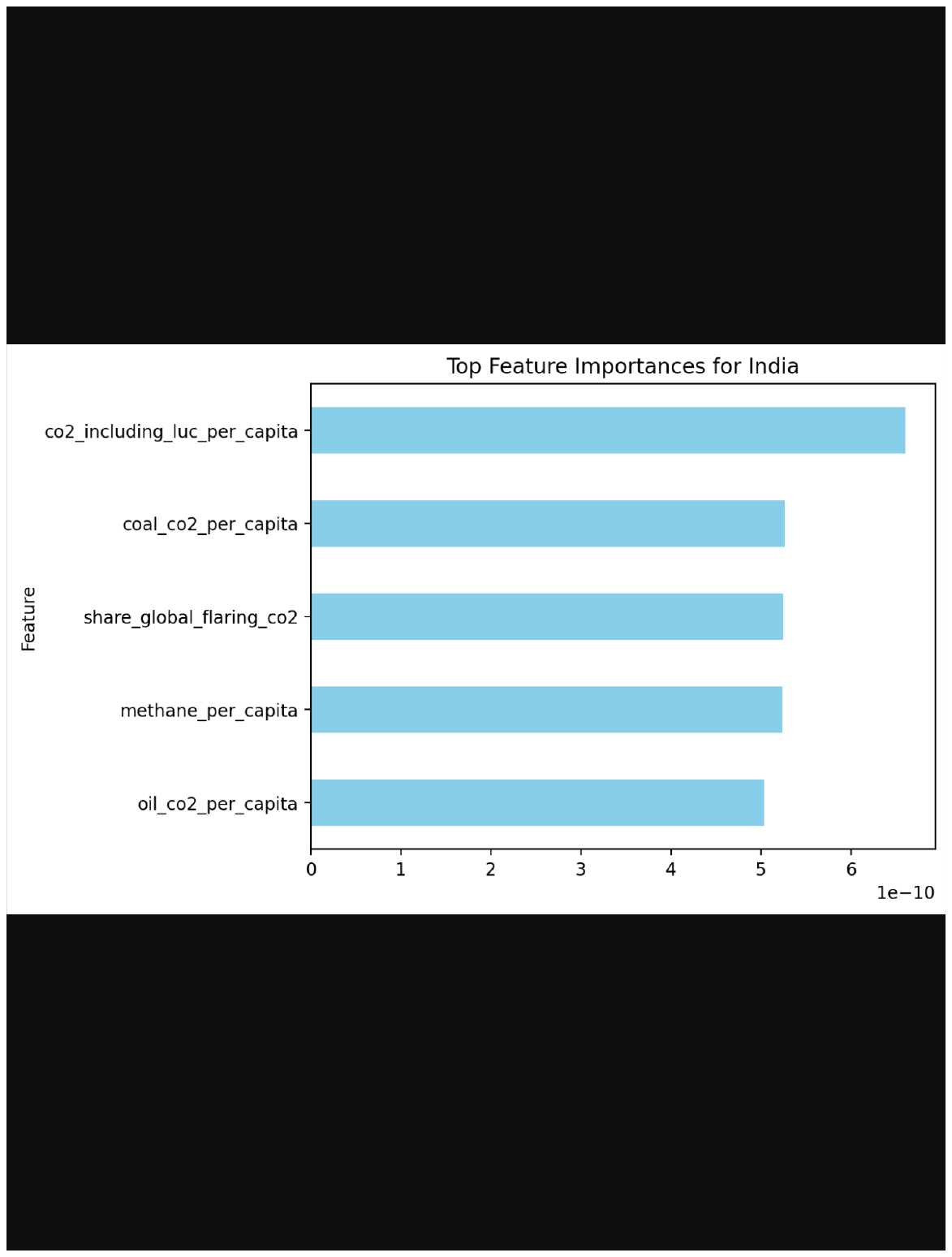}\\[2mm]
  \includegraphics[width=3.3in, trim=26 230 1 230, clip]{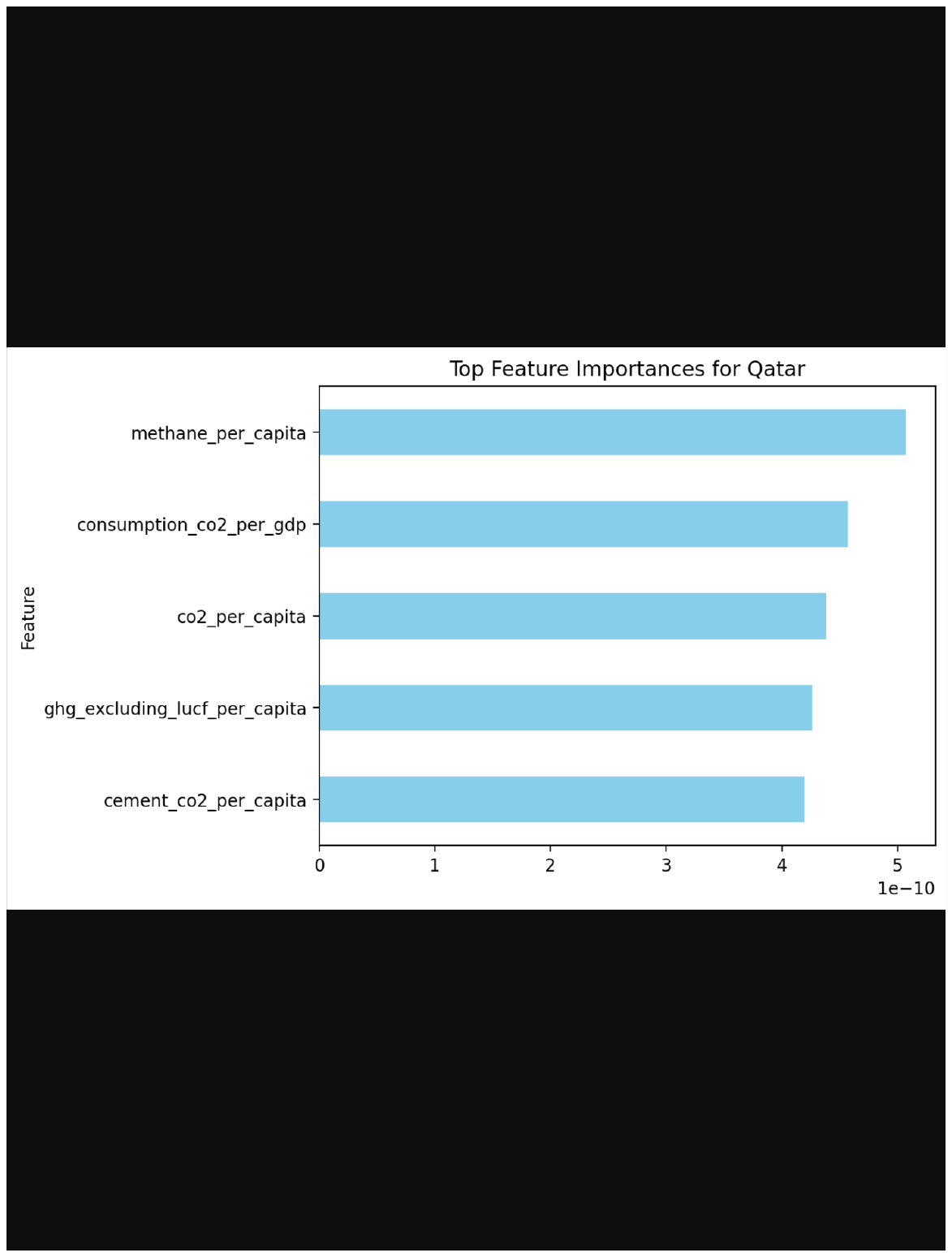}
  \caption{SHAP summary plot for Top 5 features - Local level: Bulgaria, India, Qatar}
  \label{fig:lshap}
\end{figure} 

\begin{figure}[htbp]
  \centering
  \includegraphics[width=2.5 in]{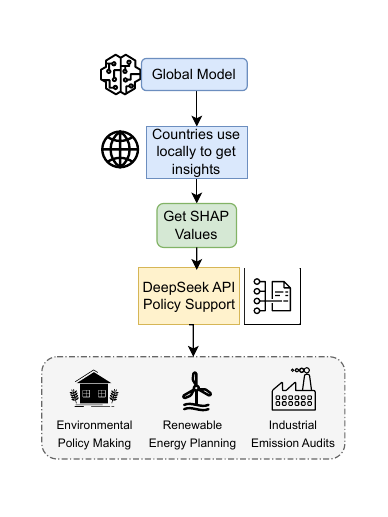}
  \caption{A real-world scenario for the model}
  \label{fig:realwuse}
\end{figure} 

Figure~\ref{fig:gshap} shows the top 5 feature summary plot to give an understanding of the feature effecting CO\textsubscript{2} at the global level which include high GHG emissions and land use change comprising of deforestation, agriculture or urban development etc., and Figure~\ref{fig:lshap} shows the top 5 feature summary plot to give an understanding of the feature effecting CO\textsubscript{2} at the local level, here the local level countries chosen are Bulgaria, India and Qatar for demonstration purposes, to identify how various features are contributing to emissions in each of these countries and to give local insights, wherein we can see that for Bulgaria coal and flaring are major contributors which is also verified in \cite{b32}, whereas in India, coal, oil-related activities and flaring contributions are major sources of emissions which is verified in \cite{b33} and lastly Qatar has high methane emissions along with carbon dioxide emissions contribution that need to be regulated as verified in \cite{b34}. This is a major advantage to help with faster and more situation-specific policy recommendations that can adequately support policymakers and stakeholders in decision-making for carbon emission monitoring and climate control, especially for low-resource economies. Figure~\ref{fig:realwuse} displays a real-world scenario use case. Additionally, the local explainability enables ease of understanding on how to make decisions for sustainability as per the region and not based on a general suggestion for the entire world. The incorporation of SHAP-based explainability also helps with understanding how the models work to make their decisions and what features they considered. This builds trust and reliability for the approach, all of which contribute to a well-rounded solution.

\section{Conclusion}
Carbon emissions are one of the most pressing challenges in climate control. Understanding their patterns and key contributing factors is important in order for us to make effective strategies. This paper proposes a federated learning-based framework that facilitates decentralized model training using emissions data from various countries while ensuring data privacy. Effective preprocessing steps were carried out,  which included imputation of missing values, feature correlation handling, and clustering-based labeling, to ensure clean and reliable input for modeling. A simple and effective neural network architecture was chosen that was integrated into a federated learning framework using Flower, allowing multiple client models to contribute to a global model without sharing raw data. To enhance transparency and trust in the model's decisions, SHAP-based explainability techniques were applied at both local and global levels, which offered insights into feature importance and decision logic. These results were simplified via a Streamlit application that utilizes the DeepSeek Chatbot model to summarize SHAP explanations into policy-relevant, human-readable insights. However, the study faces limitations such as inconsistent regional data quality, chances of error with SHAP interpretations due to correlations that can complicate results, and a lack of adequate information from some regions, causing limited analysis for some countries. Future improvements include exploring robust federated learning strategies, using hybrid or ensemble methods, and expanding the framework to real-time sources such as satellite or IoT sensors. Overall, this model, with its effective learning capabilities, can be a valuable tool for governments, environmental agencies, and policymakers to make data-driven decisions for carbon emission monitoring.

\section*{Acknowledgement}
{The authors like to express acknowledgment to the developers of the OWID-CO\textsubscript{2} dataset \cite{b23} from Our World in Data. This dataset offers an extensive account of carbon emissions and other environmental variables across nations over time.}

\end{document}